\documentclass[10pt,twocolumn,letterpaper]{article}

\PassOptionsToPackage{table}{xcolor}
\usepackage[pagenumbers]{cvpr}
\usepackage{nicefrac}

\definecolor{cvprblue}{rgb}{0.21,0.49,0.74}
\usepackage[pagebackref,breaklinks,colorlinks,allcolors=cvprblue]{hyperref}

\usepackage{tikz}
\usetikzlibrary{arrows.meta}

\usepackage{subcaption}

\def\confName{CVPR}
\def\confYear{2027}

\title{Defocus-Informed Monocular Metric Depth Estimation with a Large-Scale Light-Field Dataset}

\author{
    Bhuvanesh Murali$^{1}$ \quad Tianfu Wang$^{1}$ \quad Haoming Cai$^{1}$ \quad Adithya Pediredla$^{2}$\quad Christopher Metzler$^{1}$\\[4pt]
    $^{1}$University of Maryland, College Park \qquad $^{2}$Dartmouth College
}

\begin{document}
\maketitle

\begin{abstract}
Estimating depth from a single image is a fundamental problem in computer vision. Most modern monocular metric depth estimation methods operate on all-in-focus (AIF) images and rely heavily on semantic cues to infer scene geometry. However, these approaches often fail when semantic information is insufficient to determine the physical size of objects, leading to an inherent depth-scale ambiguity that makes monocular depth estimation from AIF images underdetermined.

It is well known that defocus blur encodes metric depth information---this is the key insight behind depth-from-defocus. 
Despite this, remarkably few monocular depth estimation algorithms are able to effectively exploit defocus information from a single image. We argue that this limitation stems primarily from the difficulty of generating photorealistic defocused training data. Most existing depth estimation models are trained using RGB-D datasets, which lack the information needed to accurately reproduce defocus effects around occlusions, reflections, and other complex optical phenomena. 

In this work, we develop and train a defocus-aware monocular depth estimation model that leverages defocus cues to recover accurate metric depth. Central to our approach is a large-scale light-field training dataset synthesized from real-world videos, which enables realistic rendering of defocus and improved depth estimation performance.
\end{abstract}

\begin{figure*}
  \centering
  \includegraphics[width=0.9\textwidth]{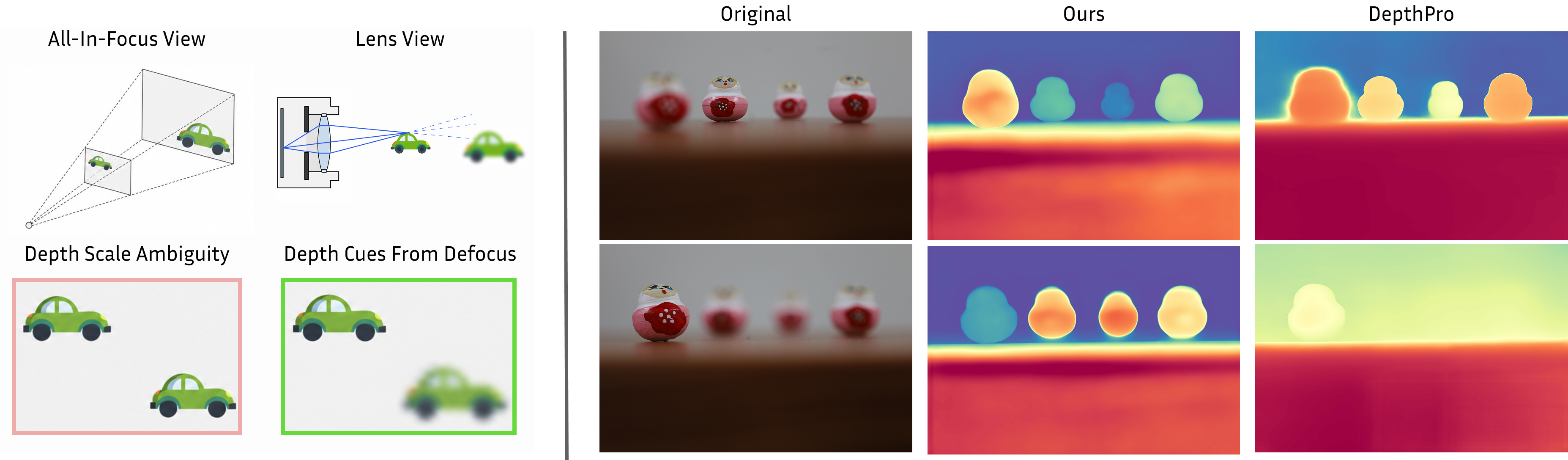}
  \caption{\textbf{Our defocus-informed depth estimation resolves the scale ambiguity of monocular depth.} Left: In an all-in-focus image, a small nearby object and a larger distant object can project identically onto the sensor, leaving their depths fundamentally ambiguous; defocus blur from a lens camera breaks this ambiguity by physically encoding depth through optics. Right: We illustrate this on a row of real-world Russian nesting dolls, where the largest doll is placed farthest from the camera to defeat the semantic size prior that monocular methods rely on. The baseline metric depth method (Depth Pro~\cite{Bochkovskii2024DepthPro}) either predicts the depth order incorrectly or fails to capture the structure of the dolls at all, while our method effectively leverages defocus cues from a single defocused image and correctly recovers the scene depth ordering and structure.}
  \label{fig:teaser}
\end{figure*}

\section{Introduction}\label{sec:introduction}
Monocular metric depth estimation (MMDE) is a fundamental imaging and vision task to predict accurate metric depth information for a scene from a singular camera viewpoint. Accurate depth estimation empowers downstream tasks, like autonomous driving \cite{autonomous}, 3D reconstruction \cite{3d_reconstruction}, and robotics \cite{robotics}. There has been tremendous success in the closely related problem of monocular (or ordinal) depth estimation through the use of contextual clues and occlusion-based information. Foundation models, like Marigold \cite{marigold}, demonstrate state-of-the-art performance on affine-invariant depth estimation by leveraging these semantic cues. 

In contrast, MMDE is an inherently difficult and under-specified problem due to depth-scale ambiguity: a small nearby object and a larger distant object can produce identical projections on a monocular image sensor (see \Cref{fig:teaser}). Most modern MMDE solutions rely on an all-in-focus (AIF) image to describe the scene and predict the metric depth~\cite{marigold, dav2}; however, this hinders accurate estimation of physical depth scale and accuracy due to the aforementioned ambiguity. Modern methods improve metric prediction performance by using relative-to-metric transfer, camera-aware formulations, and large-scale data \cite{Bhat2023ZoeDepth, Bochkovskii2024DepthPro, Piccinelli2024UniDepth}, which rely on non-physical cues to solve the inherently underdetermined problem.

Defocus blur offers a principled solution out of this ambiguity. 
Through the relationship between camera intrinsics and the resulting optical blur, defocus directly encodes metric depth of the scene.
This is the core idea behind depth-from-defocus methods~\cite{maximov2020focus, yang2022deep, ddff}. 
This motivates our central hypothesis: combining the strong scene priors of existing monocular depth models, such as Marigold, with physically grounded, blur-aware context should yield significant gains in metric depth accuracy.

\begin{figure}
    \centering
    \includegraphics[width=0.9\linewidth]{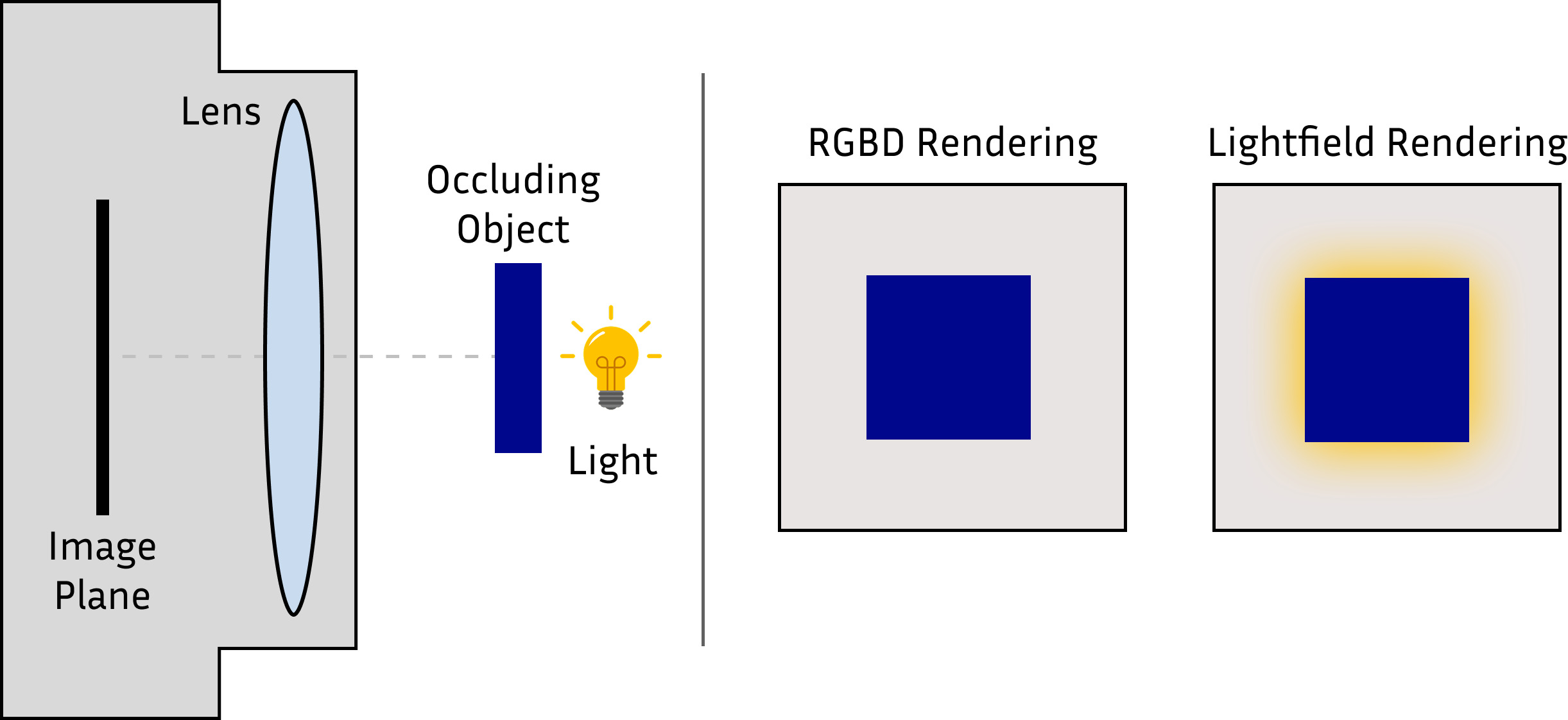}
    \caption{\textbf{Synthesis of high-fidelity defocus.} While RGB-D-based simulations often fail to accurately render occluded objects, light-field rendering correctly captures these regions---evidenced by the realistic "halo" effect around occluding object boundaries. This approach more faithfully replicates physical optical phenomena, resulting in significantly higher visual fidelity.}
    \label{fig:rgbd_lf_cartoon}
\end{figure}

A key obstacle to exploiting this complementarity is data. Prior work that exploits defocus~\cite{Ganj_2025_WACV} simulates blur synthetically from RGB-D data (e.g., Intel RealSense captures, NYU Depth V2~\cite{Silberman:ECCV12}).
This forward-model simulation is not an accurate approximation of true optical blur: it cannot faithfully reproduce depth-discontinuity effects or occlusion-induced blur boundaries, both of which depend on full knowledge of the 3D scene (see \Cref{fig:rgbd_lf_cartoon}). 
Light fields provide an alternative for blur synthesis that is more realistic and sidesteps the pitfalls of depth-based blur synthesis.
By capturing the full 5D plenoptic function, a single light field simultaneously supports physically accurate defocus synthesis via the standard refocusing integral and dense disparity supervision via stereo extraction. 
Recent advances in feed-forward light-field synthesis further enable large-scale data generation; we build on light-field synthesis techniques used for bokeh rendering~\cite{vid2bokeh}, with real-world videos derived from DL3DV~\cite{ling2024dl3dv}.

In this work, we exploit this observation to build a blur-aware monocular depth estimator. Our method takes a \emph{single large-aperture, shallow depth-of-field image} as input and passes it through a dual-branch latent diffusion architecture inspired from~\cite{flashsplit, slurpp} that jointly predicts a disparity map and the corresponding all-in-focus image. The depth branch is initialized from Marigold, inheriting its strong geometric priors; the scene branch is initialized from Stable Diffusion~\cite{stablediffusion}, capturing the natural image structure.
We train on defocused images and disparity maps synthesized from our generated light-field dataset, providing physically accurate, large-scale paired supervision that generalizes to real-world scenes.

We summarize our contributions as follows: (1) we propose and train a blur-aware neural network architecture which leverages physical defocus cues from a single defocus image to accurately predict metric depth, (2) we synthesize high-fidelity defocus through a large-scale light-field dataset, ensuring our model generalizes across a broad spectrum of environments, and (3) we demonstrate state-of-the-art defocus-informed metric monocular depth estimation.

\section{Related Work}
\subsection{Monocular Depth Estimation}
Monocular depth prediction is a long-standing mid-level vision task, but recovering accurate metric depth from a single image is fundamentally underdetermined due to depth-scale ambiguity. Early zero-shot methods such as MiDaS improved cross-dataset generalization through mixed-dataset training~\cite{Ranftl2022MiDaS}, while later models such as ZoeDepth, UniDepth, Depth Anything, Depth Anything V2, and Depth Pro further improved robustness using relative-to-metric transfer, camera-aware formulations, large-scale data, and stronger transformer backbones~\cite{Bhat2023ZoeDepth,Piccinelli2024UniDepth,Yang2024DepthAnything,dav2,Bochkovskii2024DepthPro}. Diffusion-based approaches repurpose or adapt generative priors for dense geometric prediction, demonstrating that image-generation backbones encode useful semantic and structural cues for monocular depth~\cite{marigold,Fu2024GeoWizard,He2024Lotus,Gui2025DepthFM, garcia2025fine}. 
These foundation models provide strong global geometry priors, yet their depth predictions still rely on data-driven semantic cues to resolve scale and degrade when those cues are ambiguous or unreliable. Our work addresses this by incorporating physical defocus cues from a single defocused image, providing a principled signal for metric scale that complements learned semantic priors.
    
\subsection{Defocus Cues in Metric Depth Estimation}
Defocus cues provide physically grounded depth information that can resolve the scale ambiguity inherent to monocular depth estimation, motivating a line of work that leverages focal stacks or aperture-varied image pairs as input.
A main line of work estimates dense metric depth from a full focal stack~\cite{maximov2020focus,yang2022deep,ganj2025hybriddepth,woo2025dualfocus,si2023fully}, although these methods are typically trained and evaluated in-domain on small benchmarks such as DDFF~\cite{hazirbas2018deep} or synthetic focal stacks from NYU~\cite{silberman2012indoor}, limiting generalization. \citet{zuo2026zero} address this with a transformer-based architecture that achieves strong zero-shot depth from a focal stack input.
A related line of work modifies the capture optics themselves, using coded apertures or learned phase masks to engineer point-spread functions that produce more informative blur~\cite{coded,wu2019phasecam3d,chang2019deep,ikoma2021depth}.
These approaches improve depth recoverability but require specialized hardware.
For few-shot/single-shot depth from defocus, \citet{repurposing} repurpose Marigold for zero-shot metric depth on a pair of all-in-focus and defocused data, but rely on per-scene optimization that precludes real-time use, while 
\citet{lin2013absolute} recover absolute depth from a single defocused image by fitting a parametric blur model under hand-crafted scene priors.  
In contrast, our method forgoes per-scene optimization and  leverages the strong visual priors of a pretrained diffusion model, trained on defocused images synthesized from real light-field data to combine physically accurate bokeh simulation with strong prior generalization.

\subsection{Diffusion-Based Image Decomposition}
Diffusion models~\cite{ho2020denoising, stablediffusion} have recently become a strong prior for decomposing images into physically or semantically meaningful intrinsic components. In intrinsic decomposition and inverse rendering, prior work has used diffusion to estimate albedo, materials, and lighting-related properties from single or multiple views, including material decomposition, RGB-to-intrinsic translation, albedo estimation, and arbitrary-view inverse rendering \cite{marigold,kocsis2024intrinsic,zeng2024rgbx,careaga2024colorful,djeghim2025sail,li2024idarb,zheng2025dnfintrinsic,sun2025ouroboros}. For geometry-oriented decomposition, diffusion has also been applied to surface normal estimation, improving stability and accuracy under challenging appearance variations, including transparent objects \cite{ye2024stablenormal,he2024neurallightrig,liu2026transnormal}. Beyond intrinsic and geometric factors, diffusion models have been used for reflection removal and layered image decomposition, separating transmission/reflection components or decomposing alpha-composited images into editable foreground and background layers \cite{lu2024sirr,yang2024layerdecomp,wang2025diffdecompose,zhang2024layerdiffuse}. 
Flash-Split~\cite{flashsplit} addresses reflection separation from flash/no-flash image pairs using a dual-branch latent diffusion architecture with cross-attention for transmitted/reflected component separation and a cross-latent decoder for restoring high-frequency details.
SLURPP~\cite{slurpp} extends this dual-branch latent diffusion formulation to underwater image restoration, decomposing images into clear, transmission, and backscattering components in a unified one-step framework.

\section{Method}
In this work, we propose a blur-aware neural network that exploits defocus cues to accurately predict metric depth. Our method is grounded in two observations. First, images with shallow depth-of-field defocus encode physically meaningful depth information. Second, pretrained diffusion models establish strong visual and geometric priors that can be adapted for structured prediction tasks with minimal task-specific training. 

Given a single large-aperture, shallow depth-of-field image, our model jointly predicts a disparity map and an AIF image through a dual-branch latent diffusion architecture inspired from~\cite{slurpp, flashsplit}. The depth branch is initialized from a pretrained monocular depth diffusion model Marigold \cite{marigold}. The scene branch is initialized with a pretrained text-to-image diffusion model Stable Diffusion \cite{stablediffusion}. Cross-attention between the two branches allows geometric and appearance cues to reinforce one another during prediction.

We now describe the four main components of our approach: (1) the model architecture, (2) the construction of realistic defocused image training data from light fields, (3) the generation of disparity supervision from stereo views derived from the same underlying light field, and (4) the conversion from disparity to metric depth using optical information.

\subsection{Our Model}

\begin{figure}[t]
    \centering
    \includegraphics[width=\linewidth]{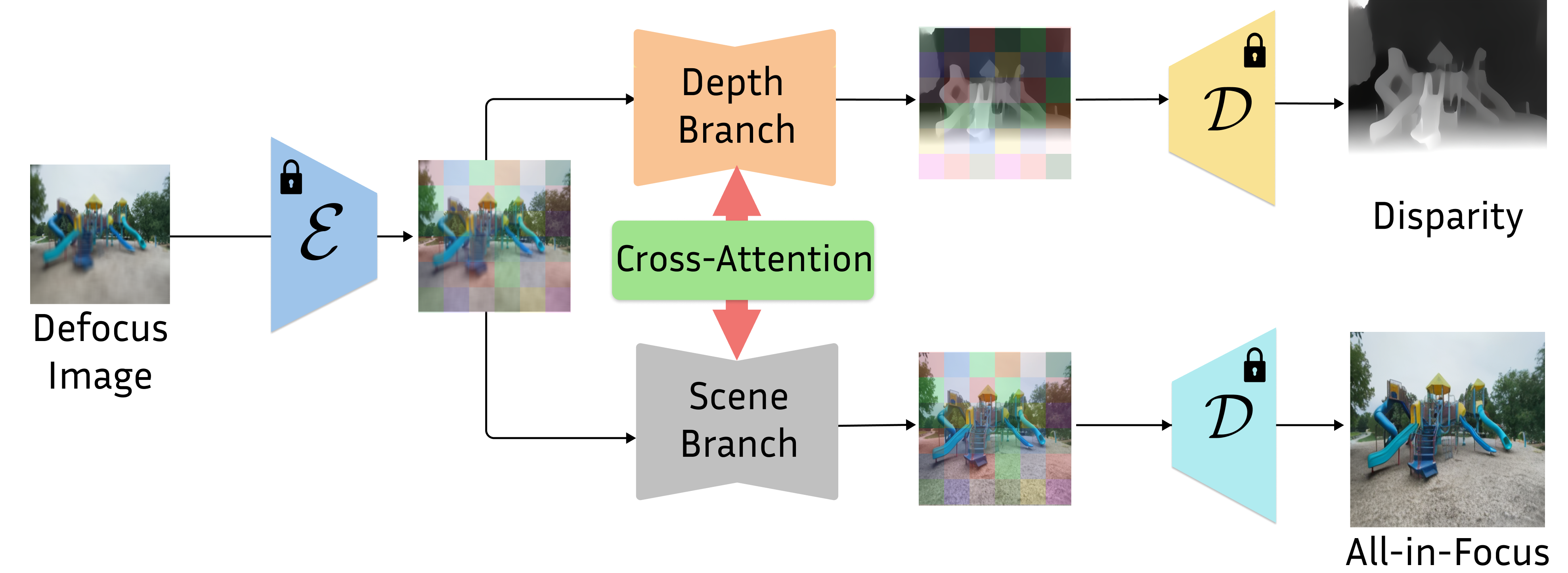}
    \caption{\textbf{Dual-branch architecture.} The dual-branch architecture consists of a scene and depth branch which simultaneously learn to predict an AIF image and a dense disparity map. The model learns a joint representation that leverages the complementary relationship between defocus, sharp scene appearance, and geometry.}
    \label{fig:arch}
\end{figure}

\subsubsection{Our Core Intuition}
Our central idea is to exploit the complementary relationship between defocus and scene geometry. A shallow depth-of-field image encodes depth-dependent blur cues that are not available in a single AIF image. In particular, objects at different depths transition into and out of focus providing a physically informative representation for depth estimation. Simultaneously, the strong priors of the foundation model backbone and the geometric structure of the captured image provide sufficient semantic information to recover the underlying AIF appearance of the scene. The underlying AIF appearance further informs accurate metric depth estimation and sharpens the metric depth map. This motivates a joint prediction framework in which the model takes the defocused image as input and simultaneously estimates both the disparity map and the corresponding AIF image. 

Our design is inspired from SLURPP~\cite{slurpp, flashsplit, garcia2025fine}: pretrained latent diffusion models contain strong priors that can be repurposed for structured vision tasks through direct task-specific fine-tuning. In our case, the two target outputs lie in closely related but distinct spaces. The AIF output lies on the manifold of natural images, while the disparity output lies on the manifold of dense geometric predictions. We therefore adopt a dual-branch architecture that injects different pretrained priors into each branch while allowing the two branches to exchange information throughout prediction. This is particularly appropriate here because scene appearance and disparity are strongly coupled: sharp scene structure helps localize depth discontinuities, while disparity helps explain the depth-varying blur observed in the input image. 

\subsubsection{Architecture Design}
We adopt a dual-branch architecture inspired from~\cite{slurpp, flashsplit} for this joint prediction, comprising a depth estimation branch to estimate pixel-level disparity and a scene branch to predict the overall in-focus scene. The depth estimation branch is initialized from a pretrained monocular depth estimation diffusion model \cite{marigold} and the scene branch is initialized from a pretrained text-to-image diffusion model \cite{stablediffusion}. Both of these provide strong priors on natural images in their respective task spaces. 

Given an input defocus image, we first encode the image into a latent representation using the frozen VAE encoder inherited from Stable Diffusion \cite{stablediffusion}. This latent representation is then processed by a dual-branch UNet architecture with inter-branch cross-attention. 
Since both outputs are predicted from the same latent input and coupled through cross-attention, the model learns a joint representation that leverages the complementary relationship between defocus, sharp scene appearance, and geometry. This architecture preserves the efficiency and prior-injection advantages of SLURPP while adapting them to the task of monocular disparity estimation from a defocus image. 
In predicting pixel-wise disparity, we hypothesize that iterative denoising is not significant for better performance as the data distribution of the predicted image is narrow and peaks at the ground truth in comparison to the general text-to-image generation task with a much wider distribution. This allows us to choose a pipeline that removes this stochasticity from the process and predict directly with a single-step inference. We leverage inter-branch cross-attention to exchange mutual cues across the complementary relationship between metric depth and the AIF image. 

\subsubsection{Training Procedure}
We train our model by fine-tuning the dual-branch latent diffusion network to jointly predict the all-in-focus (AIF) image and disparity map from the defocused image. The scene branch predicts the AIF latent, while the depth branch predicts the disparity latent, with inter-branch cross-attention allowing the two branches to exchange appearance and geometry cues. We supervise both the AIF prediction and disparity using image-quality losses based on PSNR, SSIM, and LPIPS, and an $\ell_1$ loss:
\begin{equation}
    \mathcal{L}
    =
    \lambda_1\mathcal{L}_{\mathrm{\text{Image Quality}}}
    +
    \lambda_2\|\hat d-d\|_1 .
\end{equation}
At inference time, the model predicts both AIF and disparity in a single feed-forward pass.
\subsection{Our Dataset}
\label{main:dataset}
\subsubsection{Light-Field Data}
Training a model to estimate the disparity from defocus cues requires 
large-scale paired data: realistic defocus imagery as input and accurate 
disparity maps as supervision.
RGB-D datasets offer an intuitive data source, but synthesizing 
defocus blur from depth maps is prone to edge bleeding and boundary 
artifacts when depth estimates are inaccurate. 
Real-world RGB-D captures are also limited in scale. 
Instead, light-field data offers a principled alternative. 
A single light field simultaneously enables physically 
grounded defocused image synthesis and geometric disparity extraction, completely free from depth estimation errors. 
Furthermore, recent advances in feed-forward 3D reconstruction show that synthetically generated light fields already capture rich, physically consistent scene information~\cite{vid2bokeh}. 
This framework facilitates high-volume data synthesis, providing the extensive, high-fidelity datasets necessary for robust task performance.
We therefore build our dataset following the technique from Vid2Bokeh~\cite{vid2bokeh}, a large-scale, physically consistent light-field dataset constructed from real-world videos.

In our dataset, each scene is represented as a dense 
$25\times25$ grid of sub-aperture views, forming a light field 
$L(u,v,s,t,c)$. Here $(u,v)$ are angular coordinates on the aperture 
plane, $(s,t)$ are spatial pixel coordinates, and $c$ indexes color 
channels. The dataset spans over 3,000 real-world scenes (at $960 \times 540$ pixels) from DL3DV~\cite{ling2024dl3dv} with diverse 
environments and depth ranges, providing the scale and physical realism 
necessary for large-scale depth estimation training.

\subsubsection{Focal Length Standardization}
\label{sec:focal_length_normalization}
\begin{figure}
    \centering
    \includegraphics[width=\linewidth]{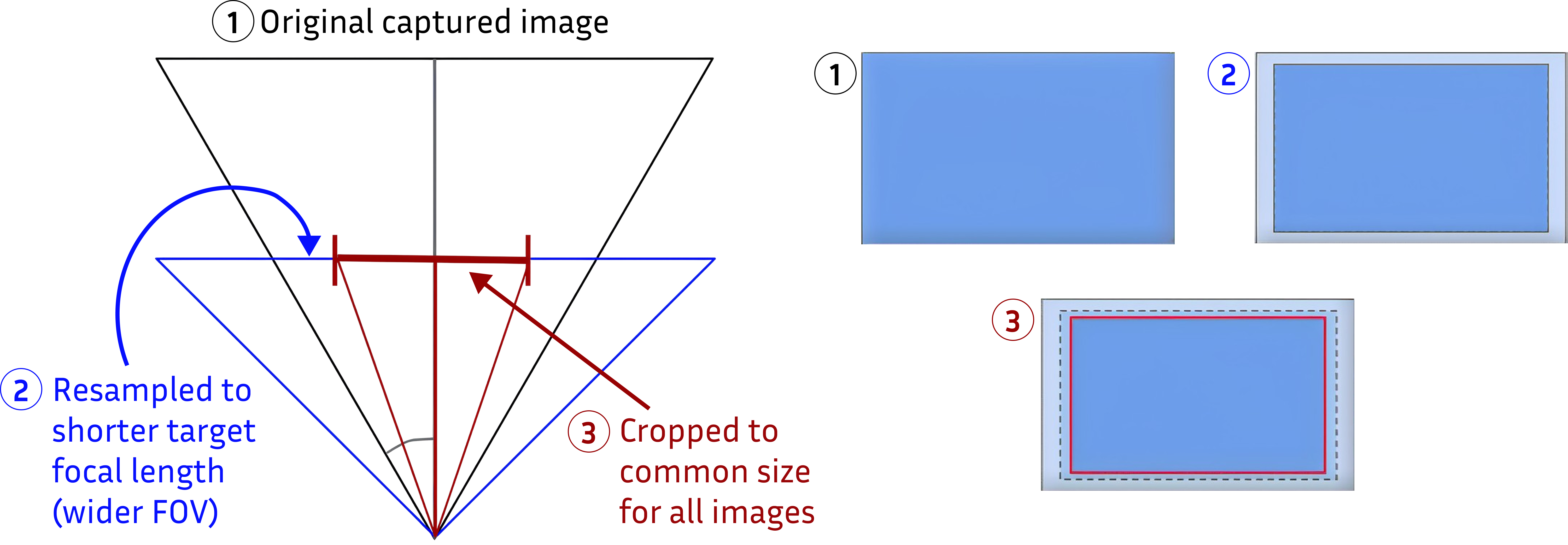}
    \caption{\textbf{Focal length standardization process.}  Illustration of the focal length standardization process discussed in \Cref{sec:focal_length_normalization}. Left (FOV Perspective): Shows three steps in the process that transform the captured image (step 1). In the second step, we reduce the focal length and inherently increase the field of view of the image by scaling and downsampling appropriately. Then, in the final step, we crop the image to ensure training images have the same dimensions and pixel count. Right (Pixel-space View): Illustrates the same process in pixel-space for an alternative perspective.}
    \label{fig:focal_length_normalization}
\end{figure}

Each scene is provided with a camera calibration derived from COLMAP SfM~\cite{colmap} and associated camera poses. The preparation pipeline undistorts the images and standardizes their intrinsics, specifically the focal length. This standardization is necessary to generate a dataset with a consistent relationship between geometry, parallax, and image formation; conversely, if focal lengths vary, the same scene geometry and camera displacements can produce different, uncorrelated image disparities and defocus blur. We transformed all images to the shortest focal length (geometrically determined to be 400 pixels) followed by cropping to a standard image size of $800 \times 448$ pixels. These transformations were implemented using fractional cropping and Lanczos resampling, with the intrinsics updated consistently. \Cref{fig:focal_length_normalization} showcases the process. 

\subsubsection{Focal Stack Synthesis}
We used pretrained LaCT novel-view synthesis~\cite{lact} to render a regular camera array in normalized scale from 20 conditioning images. We construct a dense $25 \times 25$ array of parallel cameras, centered on frame 10, to compute a dense lightfield. We select a camera spacing of $0.01$ in normalized scene units, which provided stronger parallax for stereo estimation and defocus synthesis. Note that by generating our dataset in normalized scene units, we force our model to learn defocus-specific cues rather than rely on semantic scene information. 

Given a light field $L(u,v,s,t,c)$, we synthesize focal stacks using the 
standard light-field refocusing formulation~\cite{levoy2023light} through a circular aperture. A refocused image at focal-plane parameter $\kappa$ and aperture radius $a$ 
is rendered as
\begin{equation}
\label{eq:refocus}
I(s,t,c;\,\kappa,a)
= \iint_{\mathcal{A}(a)}
L\!\left(u,v,\,s+\kappa u,\,t+\kappa v,\,c\right)
\,\mathrm{d}u\,\mathrm{d}v,
\end{equation}
where $\mathcal{A}(a)$ denotes the circular integration region of aperture 
radius $a$. For each scene, we fix the aperture radius $a$ and uniformly 
sample 5 focal-plane positions $\{\kappa_i\}_{i=1}^{5}$ spanning the 
scene depth range, producing a focal stack of 5 spatially aligned images
\begin{equation}
\label{eq:focal_stack}
\mathcal{F} = \bigl\{I(s,t,c;\,\kappa_i,\,a)\bigr\}_{i=1}^{5}.
\end{equation}
All images in $\mathcal{F}$ share the same virtual camera center. They 
are therefore guaranteed to be pixel-wise aligned, directly addressing 
the alignment challenge that limits the scale of real-world focal stack 
datasets.

For our model training and prediction, we selected a radius of 6 camera-grid steps and the second image from this focal stack $\mathcal{F}_2$ as input, with a shift of $0.5$ pixels per camera step, as it generated noticeable defocus blur while retaining shallow depth of field over portions of the subject. 

\subsection{Disparity Maps}
Given our access to large-scale light-field data, ground-truth depth 
annotations are not directly available; however, we can automatically 
generate accurate disparity maps using the stereo cues present between paired views of the light field. Further, unlike depth, disparity is bounded and does not suffer from extreme outlier values. Metric depth $Z$ is related to disparity $d$ by $Z = fB/d$, where $f$ is the camera focal length and $B$ is the baseline between 
camera positions, and $d$ denotes the disparity at each 
pixel. Since disparity and inverse metric depth differ only by a scalar, affine 
transformation, we train our model to recover scene disparity and convert to metric depth using a consistent affine transformation.

To generate our ground truth disparity, we consider the center row of our light field 
and extract the center and rightmost views as a wide-baseline stereo 
pair. We find that learning-based methods produce denser and more 
accurate disparity maps than classical alternatives. We therefore 
estimate $d$ using Fast-FoundationStereo~\cite{wen2026fastfoundationstereo}, 
a stereo foundation model that yields dense, high-accuracy estimates.
Crucially, since both the focal stack $\mathcal{F}$ and the disparity 
map $d$ are derived from the same underlying light field, they are 
inherently geometrically consistent, providing reliable paired 
supervision for large-scale training.

\subsection{Disparity to Metric Depth Conversion}
\label{sec:metric_conversion}
Our model predicts disparity in normalized synthetic scene coordinates, which does not directly correspond to metric distances. To accurately interpret these predictions on real captures, we use defocus as a connection between the training defocus renderer and real camera. A predicted disparity corresponds to a defocus radius in the synthetic images, which we equate to the radius produced by an ideal thin lens blur. This correspondence can be written as
\begin{equation}
    \alpha R \left(\gamma\hat{d} - \rho\right) = \beta \left(\frac{1}{Z} - \frac{1}{s}\right), \quad \beta = \frac{F_c f}{2N},
\end{equation}
where $\hat{d}$ is the predicted disparity, $Z$ is the metric depth, and $s$ is the real camera's focus distance. The synthetic parameters $R,\gamma,\rho$ denote the aperture radius factor, disparity decoding factor, and the refocusing shift, respectively. The real-camera parameters $F_c, f, N$ denote the focal-length conversion to pixels, physical focal length, and f-number. Rearranging yields an affine transformation in inverse depth, 
\begin{equation}
    Z = \frac{1}{c\hat{d} + b}, \quad c = \frac{\alpha R\gamma}{\beta}, \quad b = \frac{1}{s} - \frac{\alpha R \rho}{\beta}.
\end{equation}
For a specified capture setting, the conversion coefficients follow from renderer and camera metadata allowing the predicted disparity to be directly converted to metric depth. The supplementary material provides the full derivation. 

\section{Experimental Results}
\subsection{Experimental Setup}
For our pretrained backbones, we use Stable Diffusion V2 (SDV2)~\cite{stablediffusion} for the scene branch and Marigold~\cite{marigold} for our depth branch initialization. The VAE weights are initialized using the SDV2 pretrained weights. We trained the model on a single NVIDIA A6000 GPU starting at a learning rate of $10^{-5}$ with an exponential decay. We train at an image resolution of $384 \times 384$. The total training ran for 1.5 days. 

For training data, we synthesize data as described in \Cref{main:dataset} for 3,000 scenes from the DL3DV~\cite{ling2024dl3dv} dataset. For each scene, we select 20 frames to perform novel-view synthesis and generate our light field centered on the 10th frame. We separate the dataset into $282$ validation scenes, $139$ test scenes, and the remainder as training scenes. 

For generation of the focal stack and defocus images, we used shift factors $\kappa$ ranging from $0$ to $2.5$ in $0.5$ increments with an aperture radius $a$ of $6$. Ultimately, a factor of $\kappa = 0.5$ resulted in the most robust blur and resultant depth prediction. 

\subsection{Evaluation Metrics}
\label{main:eval_metrics}
Our model predicts disparity, which is inversely proportional to the metric depth of the scene. In order to properly evaluate against metric depth datasets, we use the conversion described in \Cref{sec:metric_conversion}. 

We report conventional depth metrics: Abs-Rel, defined as $\frac{1}{M}\sum_{i=1}^{M}\frac{|a_i-d_i|}{d_i}$, which captures the average relative depth error, and $\delta_1$, the proportion of pixels for which $\max(a_i/d_i,\; d_i/a_i) < 1.25$. More accurate recovery of metric depth and improved performance corresponds to lower Abs-Rel and higher $\delta_1$. We also report standard metrics MAE and RMSE. 

We report experimental results and metrics of our method and baselines on the ZEDD~\cite{zuo2026zero} dataset as it is the only large, experimentally-captured, high-quality and real-world benchmark dataset for DfD with paired ground-truth depth data for evaluation. 

\subsection{Converting to Metric Depth}
Metric depth $Z$ is inversely related to disparity $d$ by focal length $f$ and baseline $B$ expressed as $Z = fB/d$. We derive a relationship to convert our predicted disparity $\hat{d}$ to metric depth $Z$ in \Cref{sec:metric_conversion}. For the real-world dataset ZEDD, we select the aperture and focus setting for evaluation using proportional relationship between out synthesis and ZEDD's focus sweep, empirical validation depth accuracy together with visual inspection of the real inputs for similarity to the training images' defocus characteristics. This procedure selected $f/2$ and focus run 7 ($s = 4.884$ m). We then computed the corresponding depth-conversion coefficients from the ZEDD camera metadata~\cite{zuo2026zero}. 

\subsection{Baseline Comparison}
We compare our model performance to state-of-the-art models for both monocular affine-invariant depth estimation and metric depth estimation. The affine-invariant depth estimation models we compare to are DepthAnythingV2~\cite{dav2}, which predicts inverse depth, and Marigold~\cite{marigold}, which directly predicts depth. The metric depth estimation baselines are DepthAnythingV2-Metric~\cite{dav2} and DepthPro~\cite{Bochkovskii2024DepthPro}. We compare these baselines on both monocular defocus imagery ($f/2$) and all-in-focus imagery ($f/16$). We also include results from FOSSA~\cite{zuo2026zero}, the leading model on the ZEDD benchmark, which requires a full five-image focal stack. 

\subsection{Evaluation on Real World Dataset}
\label{sec:zedd}
Recent work in zero-shot depth from defocus released a new real-world data benchmark ZEDD~\cite{zuo2026zero} containing a nine image focal stack of images with in-focus planes ranging from  0.8 meters to 8 meters. Additionally, images are captured at aperture sizes $f/1.4$, $f/2$, $f/2.8$, $f/4.0$, $f/5.6$, and $f/16$. The benchmark releases a 50 image set with annotated ground truth images captured from LIDAR. 

For our evaluation, we compared the $f/2$ aperture and the image captured with a depth-of-field centered at $4.884$ meters. For the baseline performance on AIF images, we use the $f/16$ image from the dataset. For several methods (DAv2 and Marigold), we also report results after performing globally aligned least squares on a small subset of the test set and then evaluating the metrics on the remainder of the test set. These models predict affine-invariant inverse-depth and depth, implying they will not be scale-accurate, so performing least squares allows them to better calibrate to the benchmark for a fairer comparison. Results are shown in \Cref{tab:zedd_results}. 

Our method outperforms all monocular baselines, achieving a 30.8\% reduction in absolute relative difference and a 30.1\% improvement in the $\delta_1$ score compared to the next best monocular method (DepthPro). It is important to note that our model does not beat the FOSSA methodology~\cite{zuo2026zero}; however, it is important to note that FOSSA requires a full five-image focal stack, which is significantly more information than our monocular defocus-informed model. Still, it is worth noting that our monocular method closes the gap to within 5.9 percentage points on $\delta_1$ when compared to the FOSSA (ViT-S) multi-image method. 

Further, These results validate the zero-shot generalization capabilities of our approach across unseen, real-world scenes and underscore the efficacy of blur-aware neural networks in recovering high-fidelity depth estimates. Notably, DepthPro~\cite{Bochkovskii2024DepthPro} yields more accurate depth predictions on defocus images than on AIF images. This suggests that the network is implicitly leveraging blur-aware defocus cues, further reinforcing the critical role of defocus information in achieving precise metric depth estimation.
\begin{table}[t]
    \centering
    \setlength{\tabcolsep}{4pt}
    \begin{tabular}{l c c c c}
        \toprule
         Methods & Abs-Rel $\downarrow$ & $\delta_1 \uparrow$ & RMSE $\downarrow$ & MAE $\downarrow$ \\
         \midrule
         \multicolumn{5}{c}{\cellcolor{gray!20!white} \textit{Monocular Depth from Defocus}} \\
         DAv2 & 1.0069 & 0.0006 & 5.2467 & 3.4751 \\
         DAv2 (LS) & 0.6034 & 0.2505 & 2.0142 & 1.7223 \\
         Marigold & 0.8618 & $<$0.0001\phantom{0} & 3.2530 & 3.0626 \\
         Marigold (LS) & 0.5428 & 0.3334 & 2.0053 & 1.7121 \\
         DepthPro & 0.2118 & 0.6343 & 0.9280 & 0.7410 \\
         \textbf{Ours} & \textbf{0.1466} & \textbf{0.8251} & \textbf{0.8553} & \textbf{0.6401} \\
         \multicolumn{5}{c}{\cellcolor{gray!20!white} \textit{Monocular All-in-Focus}} \\
         DAv2 & 1.0014 & 0.0002 & 4.8800 & 3.4545 \\
         DAv2 (LS) & 0.6050 & 0.2464 & 2.0301 & 1.7367 \\
         Marigold & 0.8494 & $<$0.0001\phantom{0} & 3.2314 & 3.0389 \\
         Marigold (LS) & 0.5724 & 0.2960 & 2.0739 & 1.7892 \\
         DepthPro & 0.2473 & 0.4552 & 0.9906 & 0.8713 \\
         DAv2-Metric & 0.3323 & 0.1864 & 1.3731 & 1.2597 \\
         \multicolumn{5}{c}{\cellcolor{gray!20!white} \textit{Focal Stack Defocus}} \\
         FOSSA (ViT-S) & 0.0977 & 0.8843 & 0.5340 & 0.6610 \\
         FOSSA (ViT-B) & 0.0892 & 0.9179 & 0.5430 & 0.9880 \\
         \bottomrule
    \end{tabular}
    \caption{\textbf{Comparison of methods on ZEDD benchmark.} Evaluation of dual-branch architecture performance and baselines on ZEDD benchmark evaluated at $f/2$ and in-focus distance $4.884$ meters. Additionally, shows performance of baselines on AIF images. Note: models with (LS) beside them had a global least squares alignment performed using a subset of 20 images and then ran metrics on the remainder of the test set. This was due to them being unable to directly predict metric depth on raw uncalibrated outputs. FOSSA metrics are taken from their manuscript~\cite{zuo2026zero}.}
    \label{tab:zedd_results}
\end{table}
\begin{figure*}
    \centering
    \includegraphics[width=\linewidth]{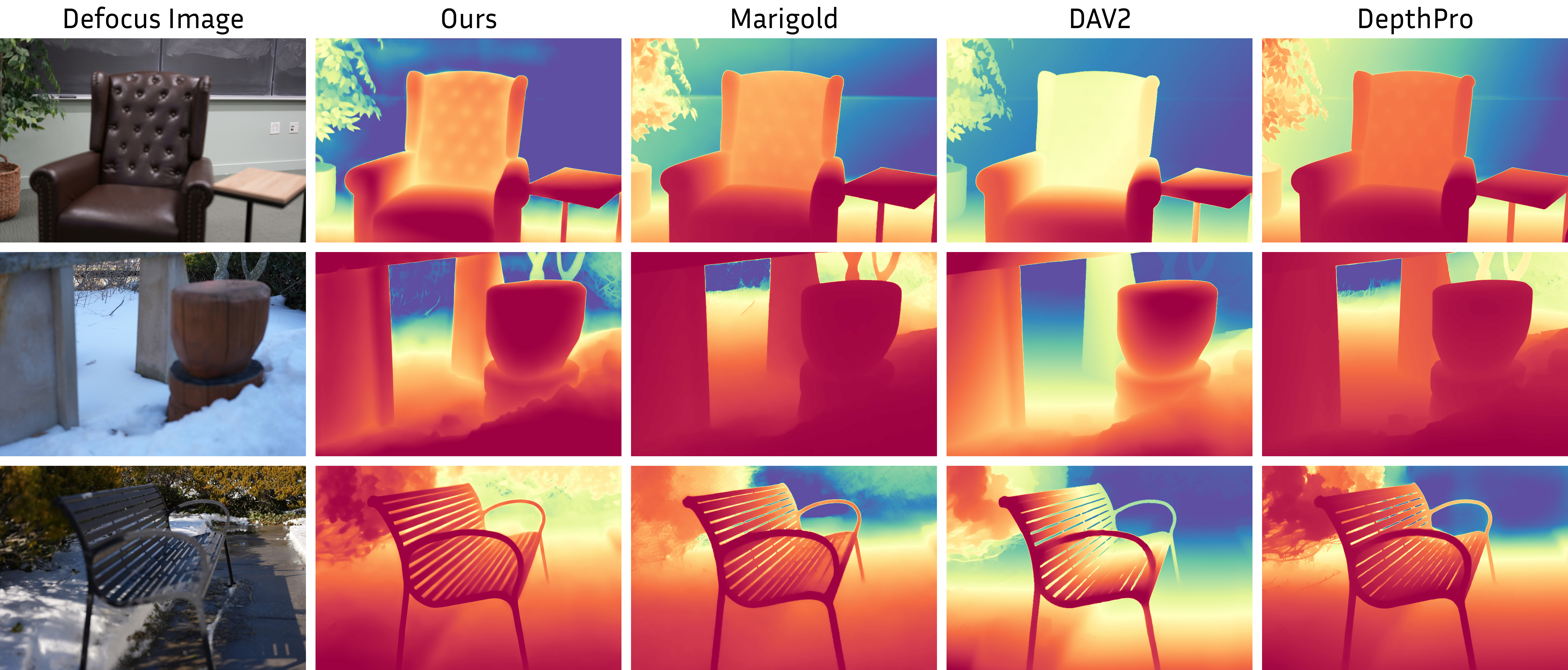}
    \caption{\textbf{Qualitative performance versus baselines on ZEDD benchmark.} Our model accurately predicts the metric scale depth of the scene and exceeds the performance of the other baselines. Additionally, our model is capable of recovering significantly more detail than the other baseline models from defocus input images. These results are showcased on the ZEDD~\cite{zuo2026zero} benchmark.}
    \label{fig:qualitative_perf_cvpr}
\end{figure*}

\subsection{Qualitative Comparisons}
\begin{figure}[h]
    \centering
    \includegraphics[width=0.9\linewidth]{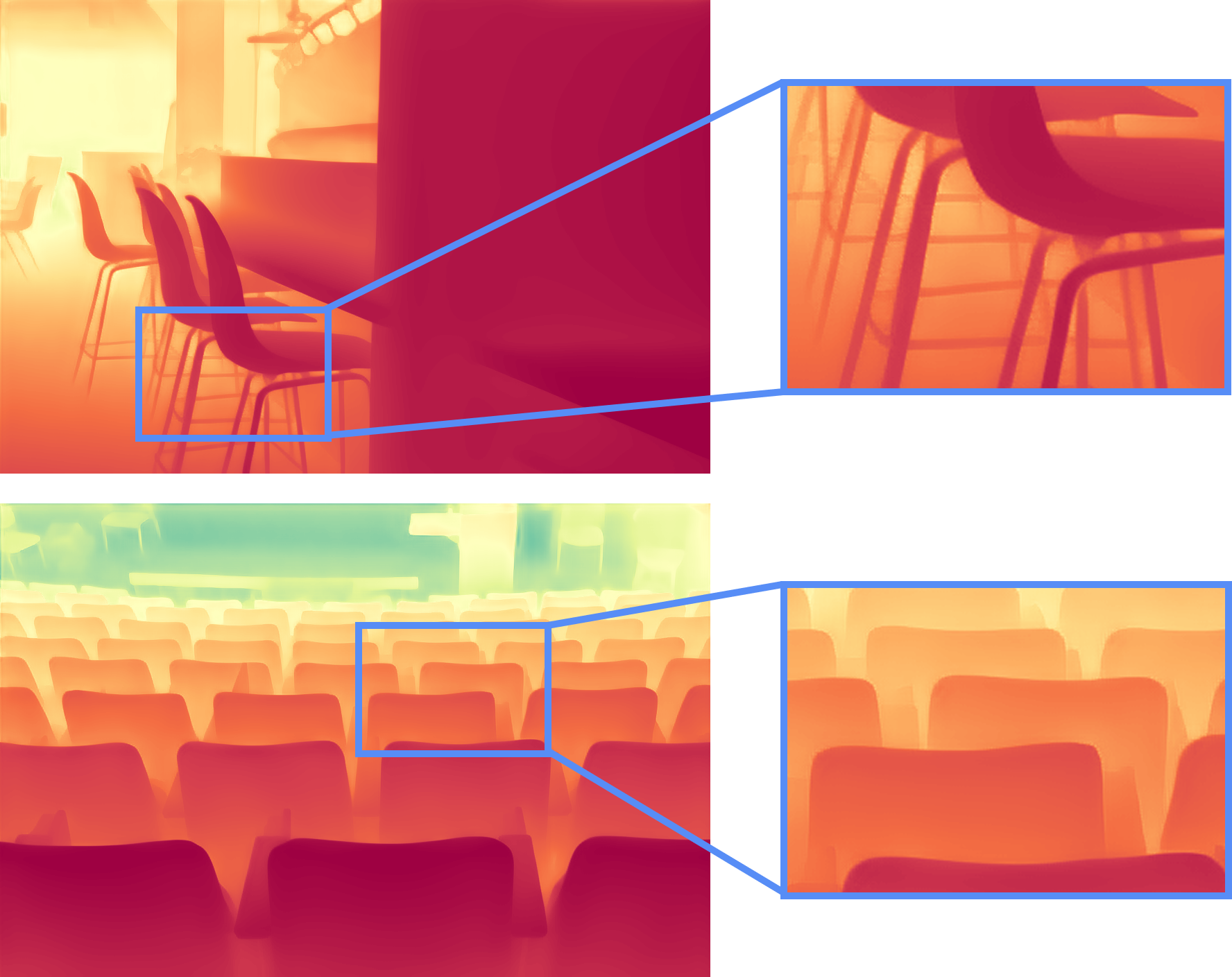}
    \caption{\textbf{Model performance on details.} Our model demonstrates capability to recover detail in scenes. Above cutouts display fine qualitative detail in scenes recovered by our model from a defocused input.}
    \label{fig:qualitative_detail_cvpr}
\end{figure}
Qualitative performance of our model relative to baselines is presented in \Cref{fig:qualitative_perf_cvpr}. As the results demonstrate, our approach captures the fine-grained structure of the scene with high fidelity. Notably, our depth reconstructions exhibit sharp edges and resolve additional objects that baselines and ground truth sometimes omit. Detailed cutout comparisons in \Cref{fig:qualitative_detail_cvpr} further highlight the efficacy of our blur-aware model, which successfully recovers intricate details such as chair legs and auditorium seating.
\subsection{Ablations}
\subsubsection{Training on Experimental Light fields}
\begin{table}[h]
    \centering
    \setlength{\tabcolsep}{4pt}
    \begin{tabular}{l c c c c}
        \toprule
         Methods & Abs-Rel $\downarrow$ & $\delta_1 \uparrow$ & RMSE $\downarrow$ & MAE $\downarrow$ \\
         \midrule
         DDFF & 0.4292 & 0.3406 & 1.7224 & 1.4094 \\
         Our Dataset & 0.1466 & 0.8251 & 0.8553 & 0.6401 \\
         \bottomrule
    \end{tabular}
    \caption{\textbf{Comparison of method on experimental light fields versus synthetic.} Performance of our dual-branch architecture when trained only on experimentally captured light fields in the DDFF dataset compared to when trained on our synthetically generated defocus dataset. These metrics are computed on the ZEDD benchmark.}
    \label{tab:ddff_comparison}
\end{table}
To demonstrate the gain from our dataset, we trained our model architecture on an experimentally captured light-field dataset with paired depth ground truth. The DDFF~\cite{ddff} dataset was one of the largest datasets that met this criteria. We trained a dual-branch model on the DDFF dataset and evaluated on Zedd. In \Cref{tab:ddff_comparison}, we see that a model trained our dataset out-performs the experimental light-field dataset. This demonstrates the effectiveness of our dense, synthetic light-field approach to generating accurate defocus blur. 

\subsubsection{Performance on Defocus Blur and AIF Image}
\begin{table}[h]
    \centering
    \begin{tabular}{l c c c c}
        \toprule
         Methods & Abs-Rel $\downarrow$ & $\delta_1 \uparrow$ & RMSE $\downarrow$ & MAE $\downarrow$ \\
         \midrule
         AIF & 0.4002 & 0.3499 & 2.4582 & 1.4963 \\
         Defocus & 0.1466 & 0.8251 & 0.8553 & 0.6401 \\
         \bottomrule
    \end{tabular}
    \caption{\textbf{Comparison of AIF and blur-aware model performance} Evaluation of a blur-aware and AIF version of our dual-branch model architecture. This demonstrates that our blur-aware model leverages the physical cues in the image to more accurately predict depth.}
    \label{tab:aif_defocus}
\end{table}
We evaluated the impact of depth cues by comparing model performance using a model trained on defocused inputs against one trained on AIF images. Our results, summarized in \Cref{tab:aif_defocus}, reveal that models utilizing defocus blur significantly outperform those using AIF images. This substantial margin suggests that the defocus cue provides critical geometric information that the model successfully leverages for improved accuracy. To ensure a fair comparison, all metrics were computed on the real-world ZEDD dataset. Further, this showcases that our blur-aware model is leveraging the physical cues to learn improved depth accuracy and not merely sharpening edges. 

\section{Limitations}
The use of defocus cues in our blur-aware model enabled accurate metric depth recovery in scenes. This suggests that denser depth predictions can be recovered by the use of additional defocus cues through a focal stack. Initial experimentation demonstrates promising results on depth recovery from a full focal stack; however, further investigation is needed. 

Additionally, our method leverages shallow depth-of-field to predict accurate depth estimates. This requires capture with large aperture lenses, which are often used in low-light settings. As a consequence, our method could be adopted and applied for accurate depth estimation in settings like low-light photography where large-aperture photography is the standard. We did not explore this in our work above, but see it as a viable extension for the future. 

\section{Conclusion}
We presented a defocus-informed approach to monocular metric depth estimation that resolves the depth-scale ambiguity of all-in-focus inputs by exploiting physically grounded blur cues.
Our dual-branch single-step diffusion model jointly predicts disparity and an all-in-focus image from a single shallow-depth-of-field capture, trained on physically accurate defocus images synthesized from generated light fields. 
Across the real-world ZEDD~\cite{zuo2026zero} benchmark, our method outperforms state-of-the-art baseline models. Ablations confirm the performance gains stem from leveraging the blur cue rather than appearance alone. Promising extensions include full focal-stack inputs and applications to low-light photography, where wide apertures are already the norm.

\section*{LLM Usage Statement}
In preparation of this work, Gemini and GPT-6.1 were used to polish wording and improve clarity across the manuscript. They were also used to gather feedback on layout and formatting refinements to figures and tables. GPT-6.1 was used through Codex to assist with scripts for managing and launching experiments and optimizing compute resource utilization. GPT-6.1 was also used to iterate on and verify mathematical derivations. All outputs were reviewed and independently verified by the authors, who take full responsibility for the contents of this paper.

\clearpage
\setcounter{page}{1}
\maketitlesupplementary

\section{Derivation of Disparity to Metric Depth Conversion}
In \Cref{sec:metric_conversion}, we establish a relationship to convert directly from a disparity prediction to metric depth values. Here, we go through the full derivation of this relationship for completeness. 

\paragraph{Synthetic refocusing blur.}
Let $z$ denote axial depth in normalized synthetic scene units, $f_s$ the native synthetic focal length, and $\beta_s$ the adjacent virtual-camera spacing. Across a stereo baseline spanning $M$ camera spacings, ideal stereo disparity $d_s$ and normalized disparity $\hat{d}$ (with normalization constant $C$) satisfy
\begin{equation}
d_s = \frac{f_s M \beta_s}{z}, \quad \hat{d} = \frac{d_s}{C} \implies z = \frac{f_s M \beta_s}{C \hat{d}}.
\label{eq:synth_stereo}
\end{equation}
Defining the disparity decoding factor $\gamma \triangleq C/M$, the disparity between adjacent virtual views is
\begin{equation}
q = \frac{d_s}{M} = \gamma \hat{d}.
\label{eq:adj_disp}
\end{equation}
In our light-field refocusing renderer, a virtual view at angular coordinate $u$ displaces a scene feature by $-qu$, while the refocusing operator applies a counter-shift of $+\rho u$, leaving a residual shift of $(\rho - q)u$. Integrating over a circular aperture of radius $R$ yields a blur-support radius of $R|q - \rho|$, or in signed form: 
\begin{equation}
r_s = R(q - \rho) = R\left(\gamma \hat{d} - \rho\right).
\label{eq:synth_blur}
\end{equation}
During training, resizing input images horizontally by $\alpha$ (while disparity labels retain native units and center-cropping introduces no further scaling) scales the horizontal synthetic blur radius to
\begin{equation}
r_{s,x} = \alpha R\left(\gamma \hat{d} - \rho\right).
\label{eq:synth_blur_resized}
\end{equation}

\paragraph{Real thin-lens canonical blur.}
Consider a real thin lens with physical focal length $f$, f-number $N$, entrance-pupil diameter $D = f/N$, and sensor pixel pitch $h$. For an object at metric depth $Z$ and focus distance $s$, the thin-lens image distances are
\begin{equation}
v_Z = \frac{fZ}{Z - f}, \qquad v_s = \frac{fs}{s - f}.
\label{eq:thin_lens}
\end{equation}
By similar triangles, an out-of-focus point at depth $Z$ forms a blur circle of diameter $D|1 - v_s/v_Z|$ on the sensor plane at $v_s$. Dividing by $2h$ converts diameter to radius in pixels, and taking signed defocus as positive gives $r_{\text{sensor}} = \frac{D}{2h}(1 - v_s/v_Z)$. Substituting $D = f/N$ and the thin-lens identity $\frac{1}{v_s} - \frac{1}{v_Z} = \frac{1}{Z} - \frac{1}{s}$ yields
\begin{equation}
r_{\text{sensor}} = \frac{v_s}{h}\frac{f}{2N}\left(\frac{1}{Z} - \frac{1}{s}\right).
\label{eq:sensor_blur}
\end{equation}

Zedd captures are warped into a canonical focus space~\cite{zuo2026zero}. Locally approximating this warp as an isotropic scale $w_s = F_c / (v_s / h)$, where $F_c$ is the canonical focal length in output pixels, cancels the focused projection factor $v_s/h$ and yields
\begin{equation}
r_c = w_s r_{\text{sensor}} = \beta\left(\frac{1}{Z} - \frac{1}{s}\right), \qquad \beta \triangleq \frac{F_c f}{2N}.
\label{eq:canonical_blur}
\end{equation}

\paragraph{Disparity-to-depth conversion and final form.}
Assuming the network's predicted $\hat{d}$ preserves the signed blur relationship of Eq.~\eqref{eq:synth_blur_resized} on real images, we equate $r_{s,x} = r_c$:
\begin{equation}
\alpha R\left(\gamma \hat{d} - \rho\right) = \beta\left(\frac{1}{Z} - \frac{1}{s}\right).
\label{eq:blur_match}
\end{equation}
Solving Eq.~\eqref{eq:blur_match} for $1/Z$ gives
\begin{equation}
\frac{1}{Z} = \frac{\alpha R \gamma}{\beta}\,\hat{d} + \left(\frac{1}{s} - \frac{\alpha R \rho}{\beta}\right),
\label{eq:inv_depth}
\end{equation}
which rearranges into the affine inverse-depth conversion
\begin{equation}
Z = \frac{1}{c\hat{d} + b}, \qquad c = \frac{\alpha R \gamma}{\beta}, \qquad b = \frac{1}{s} - \frac{\alpha R \rho}{\beta},
\label{eq:final_symbolic}
\end{equation}
where $c, b$ have units of $\text{m}^{-1}$ and $Z(\hat{d}_f) = s$ by construction.

\begin{table}[h]
\centering
\footnotesize
\caption{Renderer and camera parameters. Zedd evaluation setting ($f/2$, focus distance $s$).}
\label{tab:optical_params}
\begin{tabular}{llr}
\toprule
Symbol & Parameter & Value \\
\midrule
\multicolumn{3}{l}{\emph{Synthetic Renderer ($800{\times}448 \to 685{\times}384$ resize)}} \\
$f_s,\, \beta_s$ & Native focal length, view spacing & $400\text{ px},\; 0.01$ \\
$M,\, C$ & Stereo baseline span, disparity norm & $12,\; 160$ \\
$\gamma$ & Disparity decoding factor ($C/M$) & $40/3$ \\
$R,\, \rho$ & Aperture radius factor, refocus shift & $6,\; 0.5\text{ px/step}$ \\
$\alpha$ & Horizontal resize factor ($685/800$) & $0.85625$ \\
\midrule
\multicolumn{3}{l}{\emph{Zedd Camera ($1024\text{ px}$ output width, $f/2$)}} \\
$f,\, N$ & Physical focal length, f-number & $0.05\text{ m},\; 2.0$ \\
$F_c$ & Canonical focal length ($2644.70 \times \frac{1024}{1824}$) & $1484.74\text{ px}$ \\
$\beta$ & Canonical optical scale ($F_c f / 2N$) & $18.5593\text{ px}\cdot\text{m}$ \\
$s$ & Real focus distance & $4.8841\text{ m}$ \\
\bottomrule
\end{tabular}
\end{table}

Substituting the parameters from Table~\ref{tab:optical_params} gives $r_{s,x} = 68.5\,\hat{d} - 2.56875$ (with $\hat{d}_f = 0.0375$) and
\begin{align}
c &= \frac{68.5}{18.5593} \approx 3.6909\text{ m}^{-1}, \label{eq:c_num} \\
b &= \frac{1}{4.8841} - \frac{2.56875}{18.5593} \approx 0.06634\text{ m}^{-1}, \label{eq:b_num}
\end{align}
yielding the final conversion formula:
\begin{equation}
Z\text{ [m]} = \frac{1}{3.6909\,\hat{d} + 0.06634}.
\label{eq:final_numeric}
\end{equation}

\section{Light-Field \& RGBD Rendering}
\begin{figure}[h]
    \centering
    \includegraphics[width=0.9\linewidth]{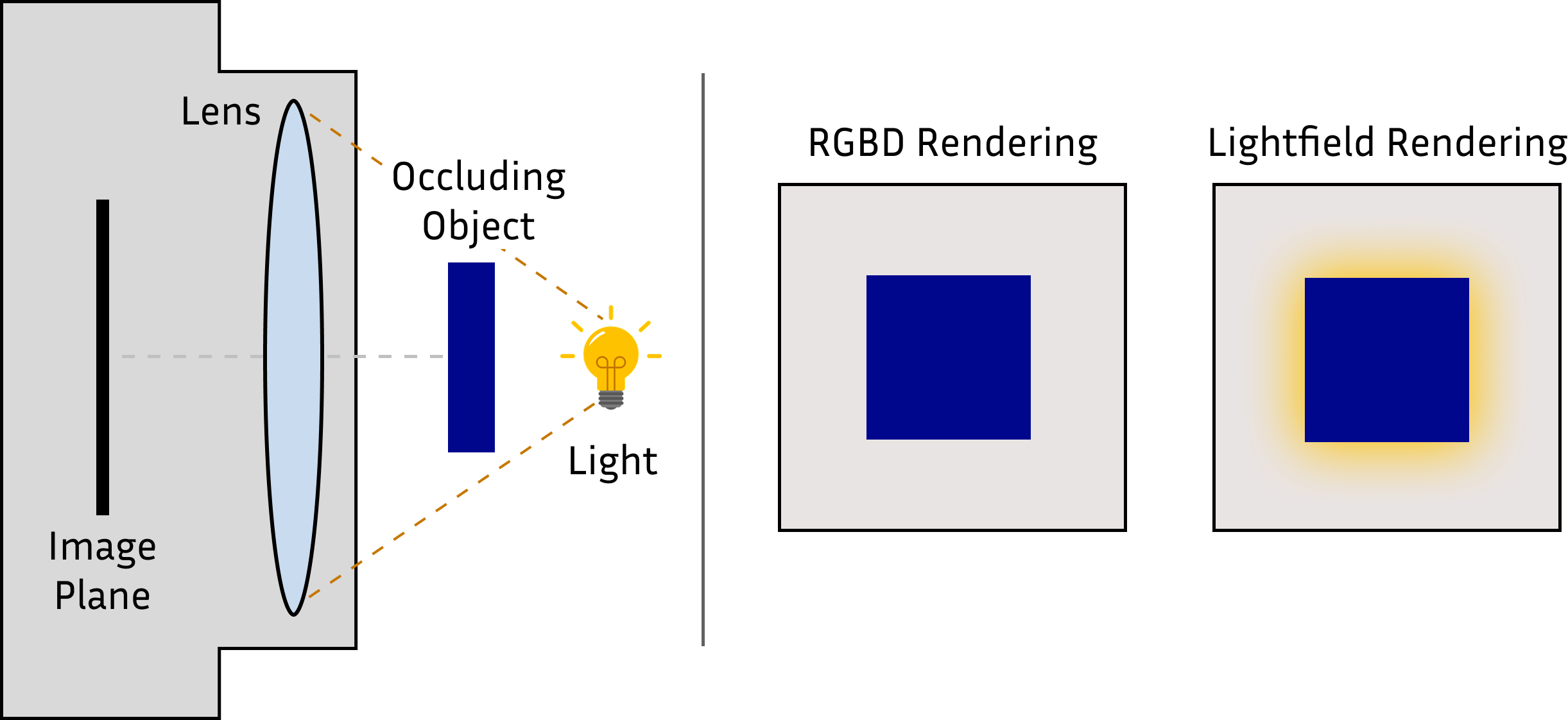}
    \caption{\textbf{Synthesis of high-fidelity defocus.} While RGBD-based approaches fail to render occluded regions, light-field rendering accounts for light rays striking the wider aperture of the lens. By tracing these rays, it faithfully reproduces the realistic ``halo'' effect around occluding object boundaries.}
    \label{fig:rgbd_lf_cartoon_v2}
\end{figure}

In this section, we explore the theory behind using light-field synthesis and how it captures details that RGBD synthesis fails to capture, when it comes to simulating defocus images as shown in \Cref{fig:rgbd_lf_cartoon_v2}. 

A single RGBD image records the color and depth of the first visible surface along each viewing ray. When the foreground occluder hides the background light, that light is absent from the input. Defocus synthesis therefore lacks its contribution unless the hidden content is inferred or supplied separately.
\begin{center}
    \resizebox{0.8\linewidth}{!}{\begin{tikzpicture}[x=1cm,y=1cm,>=Latex,font=\sffamily\small]
\path[use as bounding box] (-1.8,-2.15) rectangle (7,2.2);
\definecolor{gold}{RGB}{225,157,24}
\definecolor{navy}{RGB}{30,55,107}
\definecolor{teal}{RGB}{22,132,132}
\draw[gray!35,densely dashed] (-.4,0)--(6.5,0);
\draw[gray!65,densely dashed,thick] (6,0)--(3,0);
\fill[navy] (2.93,-.7) rectangle (3.07,.7);
\node[align=center] at (3,1.8) {Foreground\\occluder};
\fill[gold] (6,0) circle (.11);
\foreach \a in {0,45,...,315}{\draw[gold,thick] (6,0)++(\a:.17)--++(\a:.1);}
\node[align=center] at (6,-1.2) {Background\\light point};
\node[font=\sffamily\scriptsize,text=gray!75,align=center] at (4.65,1.1) {Central ray\\blocked};
\draw[gray!40,densely dashed] (0,0)--(2.9,0);
\draw[navy,very thick,->] (2.9,0)--(0,0);
\fill[navy] (0,0) circle (.09);
\node[align=center,anchor=east] at (-.18,0) {Reference\\viewpoint};
\node[font=\sffamily\scriptsize,text=navy,align=center] at (1.35,.65)
 {Recorded pixel:\\occluder color + depth};
\end{tikzpicture}
}
\end{center}

A light field records rays from multiple viewpoints, allowing offset views to observe background light around the occluder. Integrating these rays during defocus synthesis preserves this background contribution, reproducing the blur and glow near the occluder’s silhouette.
\begin{center}
    \resizebox{0.8\linewidth}{!}{\begin{tikzpicture}[x=1cm,y=1cm,>=Latex,font=\sffamily\small]
\path[use as bounding box] (-1.8,-2.15) rectangle (7,2.2);
\definecolor{gold}{RGB}{225,157,24}
\definecolor{navy}{RGB}{30,55,107}
\definecolor{teal}{RGB}{22,132,132}
\draw[gray!35,densely dashed] (-.4,0)--(6.5,0);
\draw[gray!65,densely dashed,thick] (6,0)--(3,0);
\fill[navy] (2.93,-.7) rectangle (3.07,.7);
\node[align=center] at (3,1.8) {Foreground\\occluder};
\fill[gold] (6,0) circle (.11);
\foreach \a in {0,45,...,315}{\draw[gold,thick] (6,0)++(\a:.17)--++(\a:.1);}
\node[align=center] at (6,-1.2) {Background\\light point};
\node[font=\sffamily\scriptsize,text=gray!75,align=center] at (4.65,1.1) {Central ray\\blocked};
\draw[teal!70,line width=2pt] (0,-2)--(0,2);
\foreach \h in {-1.8,1.8}{
  \draw[gold,line width=1.1pt,->] (6,0)--(0,\h);
  \fill[teal] (0,\h) circle (.075);
}
\fill[gray] (0,0) circle (.075);
\draw[gray!50,densely dashed] (0,0)--(2.9,0);
\node[align=center,anchor=east] at (-.18,0) {Aperture\\samples};
\end{tikzpicture}
}
\end{center}

We demonstrate this concept in Blender and show defocus rendering using our light-field methodology versus RGBD synthesis. 
\begin{figure}[h]
  \centering
  \begin{subfigure}[t]{0.32\linewidth}
      \centering
      \includegraphics[width=\linewidth]{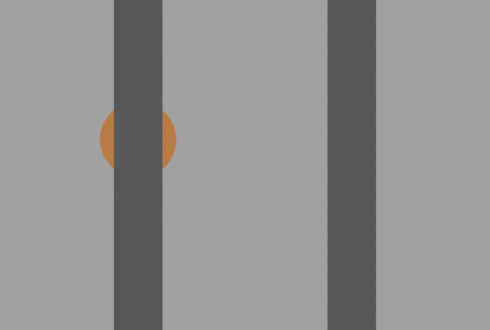}
      \caption{Central RGB AIF capture}
      \label{fig:central-capture}
  \end{subfigure}
  \hfill
  \begin{subfigure}[t]{0.32\linewidth}
      \centering
      \includegraphics[width=\linewidth]{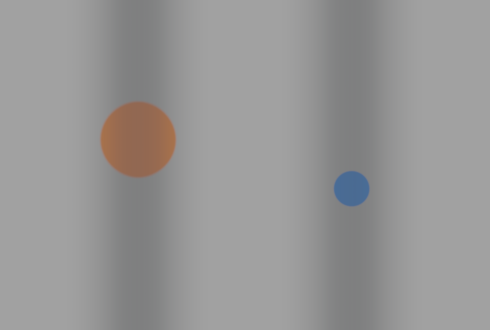}
      \caption{Light-field refocusing}
      \label{fig:light-field-refocusing}
  \end{subfigure}
  \hfill
  \begin{subfigure}[t]{0.32\linewidth}
      \centering
      \includegraphics[width=\linewidth]{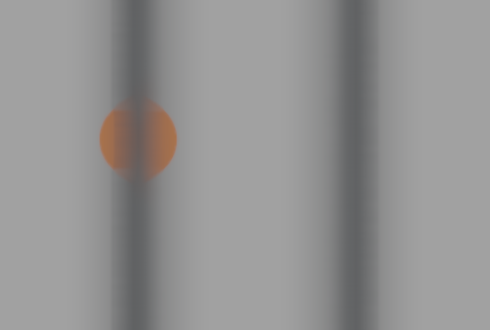}
      \caption{Single-view RGBD refocusing}
      \label{fig:rgbd-refocusing}
  \end{subfigure}
  \caption{\textbf{Refocusing under occlusion.}
      The light field captures background content hidden from the central
      view, enabling defocus synthesis that single-view RGBD cannot fully
      reproduce. This is all modeled in Blender.}
  \label{fig:occlusion-refocusing}
\end{figure}

\Cref{fig:occlusion-refocusing} compares light-field and single-view RGBD
refocusing at 45\,cm. In the sharp AIF image
(\Cref{fig:central-capture}), the orange object is partially visible,
while the blue object is completely hidden behind the right foreground
bar. Light-field refocusing (\Cref{fig:light-field-refocusing}) reveals
both objects behind the defocused bars by combining observations from
different aperture positions. The RGBD reconstruction
(\Cref{fig:rgbd-refocusing}) retains observed orange content but misses
the blue contribution, which is absent from its central input.
All panels use the same crop, exposure, and tone mapping.

\section{Comparison with Training on RGBD Dataset}
In order to evaluate the effectiveness of our large-scale synthesized light-field dataset, we wanted to compare our dual-branch model architecture trained on the light-field dataset versus the same architecture trained on defocus cues from an RGBD dataset. We followed the technique used by ZEDD \cite{zuo2026zero} to generate the RGBD dataset in a standardized methodology. 

We construct 3,000 paired defocus--all-in-focus (AIF) training examples from
1,500 Hypersim~\cite{hypersim} indoor views and 1,500 TartanAir~\cite{tartanair} outdoor views. All 3,000 examples are
used for training; ZEDD images are excluded from synthesis and training. We retain the original RGB image as the AIF target and express aligned depth
as camera-axis distance $Z$ in meters. Hypersim's ray-distance maps are
converted using the supplied camera intrinsics; TartanAir's depth arrays are
used directly. We generate one defocused observation per RGBD view using the FOSSA CUDA power-exponential PSF renderer~\cite{zuo2026zero}. Rendering uses a fixed focus distance of $s=1.2$ m, aperture $N=1.4$, exponent $p=2$, and a $31\times31$-pixel kernel.

We adopt the thin-lens CoC and generalized PSF model accompanying ZEDD in
FOSSA~\cite{zuo2026zero}. For depth $Z$, focus distance $s$, physical focal length $f$, and f-number $N$,
the CoC diameter in meters is
\begin{equation}
 c_{\mathrm{phys}}(Z)=\frac{|Z-s|}{Z}\frac{f^2}{N(s-f)}.
 \label{eq:rgbd_coc_diameter}
\end{equation}

The adopted ZEDD renderer converts this physical diameter to a radius in pixels:
\begin{equation}
 r(Z)=\frac{c_{\mathrm{phys}}(Z)}{2h}
 =\frac{|Z-s|f^2}{2Nh Z(s-f)}.
 \label{eq:rgbd_coc_radius}
\end{equation}
The implementation adds $10^{-8}$ to $Z$ in the denominator for numerical
stability. For a source pixel $\mathbf y$ with radius $r_{\mathbf y}$, the
unnormalized power-exponential PSF at offset $\boldsymbol\xi$ is
\begin{equation}
 w_{\mathbf y}(\boldsymbol\xi)=\frac{1}{r_{\mathbf y}^{2}}
 \exp\!\left[-2\left(\frac{\|\boldsymbol\xi\|_2^2}
 {r_{\mathbf y}^{2}}\right)^{p/2}\right].
 \label{eq:rgbd_psf}
\end{equation}
With $p=2$, this is Gaussian-shaped with standard deviation
$r_{\mathbf y}/2$. The same family approaches a disk-shaped profile as
$p\rightarrow\infty$, but our training synthesis keeps $p=2$ fixed.
For output pixels, the pinned CUDA implementation
accumulates neighboring source-pixel contributions and normalizes them:
\begin{equation}
 I_{\mathrm{def}}(\mathbf x)=
 \frac{\sum_{\mathbf y\in\mathcal A_{\mathbf x}}
 w_{\mathbf y}(\mathbf x-\mathbf y)I_{\mathrm{AIF}}(\mathbf y)}
 {\sum_{\mathbf y\in\mathcal A_{\mathbf x}}
 w_{\mathbf y}(\mathbf x-\mathbf y)}.
 \label{eq:rgbd_image_formation}
\end{equation}

Following synthesis, we apply the same preprocessing as in our original training pipeline. To avoid numerical instability from large far-field depth values, we train on normalized inverse depth,
\begin{equation}
    \tilde{q} = \frac{Z^{-1}}{C_{\text{inv}}}, \qquad Z = (C_{\text{inv}}\tilde{q})^{-1},
\end{equation}
where $Z$ denotes metric depth and $C_{\text{inv}}$ is the upper inverse-depth normalization bound. Pixels with invalid source depth or $Z^{-1} > C_{\text{inv}}$ are masked out during training rather than clipped into the valid target range $[0, 1]$.

We evaluate metric-depth predictions across the ZEDD dataset, with each model using its fixed metric conversion. The RGBD model was trained at $f/1.4$ and a $1.2$\,m focus distance. Table~\ref{tab:rgbd_conditions} compares RGBD across its nominal training-matched setting ($f/1.4$, run~2 at $1.199$\,m), the best operating point from an aperture-and-focus sweep ($f/2.8$, run~3 at $1.670$\,m), and the reference capture ($f/2.0$, run~7 at $4.884$\,m).

\begin{table}[h]
    \centering
    \setlength{\tabcolsep}{4.5pt}
    \begin{tabular}{l l c c c}
        \toprule
        Method & Selection & Abs-Rel $\downarrow$ & RMSE $\downarrow$ & $\delta_1$ $\uparrow$ \\
        \midrule
        RGBD & Match & 0.556 & 1.950 & 0.298 \\
        RGBD & Sweep & 0.252 & 1.214 & 0.597 \\
        RGBD & Ref.  & 0.824 & 2.635 & 0.055 \\
        \midrule
        Ours & Ref.  & 0.147 & 0.856 & 0.825 \\
        \bottomrule
    \end{tabular}
    \caption{\textbf{Metric-depth results across optical configurations.} We evaluate the RGBD-trained model (following the ZEDD~\cite{zuo2026zero} protocol) at its nominal training setting (\textit{Match}), its best operating point from an aperture-and-focus sweep (\textit{Sweep}), and the reference capture used to evaluate our model (\textit{Ref.}).}
    \label{tab:rgbd_conditions}
\end{table}

As shown in Table~\ref{tab:rgbd_conditions}, even after selecting its strongest optical configuration across an aperture-and-focus sweep, RGBD (Sweep) trails Ours (Ref.) by wide margins across every metric—exhibiting 71.4\% higher Abs-Rel, 41.8\% higher RMSE, and 22.8 percentage points lower $\delta_1$ accuracy. This indicates that light-field synthesis produces more faithful defocus blur cues, yielding substantially more accurate metric-depth predictions.

\section{Comparison of Single versus Dual Branch Architectures}
To isolate the impact of joint representation learning, we ablate the dual-branch design against a single-branch variant. For the single-branch variant, we remove the central cross-attention block and train only the depth branch to predict disparity, converting the output to metric depth via our established derivation under the same training schedule. \Cref{tab:single_dual} summarizes the quantitative comparison.
\begin{table}[h]
    \centering
    \begin{tabular}{l c c c}
        \toprule
         Methods & Abs-Rel $\downarrow$ & $\delta_1 \uparrow$ & RMSE $\downarrow$ \\
         \midrule
         Single Branch & 0.1413 & 0.7762 & 0.9545 \\
         Dual Branch & 0.1467 & 0.8250 & 0.8562  \\
         \bottomrule
    \end{tabular}
    \caption{\textbf{Comparison of single and dual branch architecture performance.} Evaluation of a single-branch and dual-branch version of our model trained on the same synthesized light-field dataset.}
    \label{tab:single_dual}
\end{table}

As shown in \Cref{tab:single_dual}, the dual-branch architecture improves $\delta_1$ by 4.9 percentage points and reduces RMSE by 10.3\%, while maintaining a comparable Abs-Rel. Since RMSE is particularly sensitive to large outliers, this reduction indicates that cross-attention with the all-in-focus scene branch suppresses major structural depth errors. Overall, these results confirm that jointly predicting an all-in-focus image and disparity exploits complementary cross-task cues that transfer to downstream metric depth estimation.

\section{Comparison of Loss Functions on Model Performance}
We further compare $\mathcal{L}_1$ supervision against a multi-term structural objective described in the main manuscript for the dual-branch architecture which jointly predicts an all-in-focus (AIF) image and disparity.
\begin{table}[h]
    \centering
    \begin{tabular}{l c c c}
        \toprule
         Methods & Abs-Rel $\downarrow$ & $\delta_1 \uparrow$ & RMSE $\downarrow$ \\
         \midrule
         $\mathcal{L}_1$ & 0.1337 & 0.8349 & 0.8831 \\
         Combined & 0.1467 & 0.8250 & 0.8562 \\
         \bottomrule
    \end{tabular}
    \caption{\textbf{Comparison of disparity supervision objectives.} Evaluation on the ZEDD dataset \cite{zuo2026zero} for the two different loss functions to evaluate their effect on disparity prediction.}
    \label{tab:disp_loss}
\end{table}

$\mathcal{L}_1$ supervision achieves lower Abs-Rel and higher $\delta_1$, whereas the combined objective reduces RMSE by 3.0\%. This pattern suggests that structural and latent terms improve relative disparity geometry even when raw uncalibrated scale favors pure $\mathcal{L}_1$.

\section{Additional Qualitative Results}
\begin{figure*}
    \centering
    \includegraphics[width=0.9\linewidth]{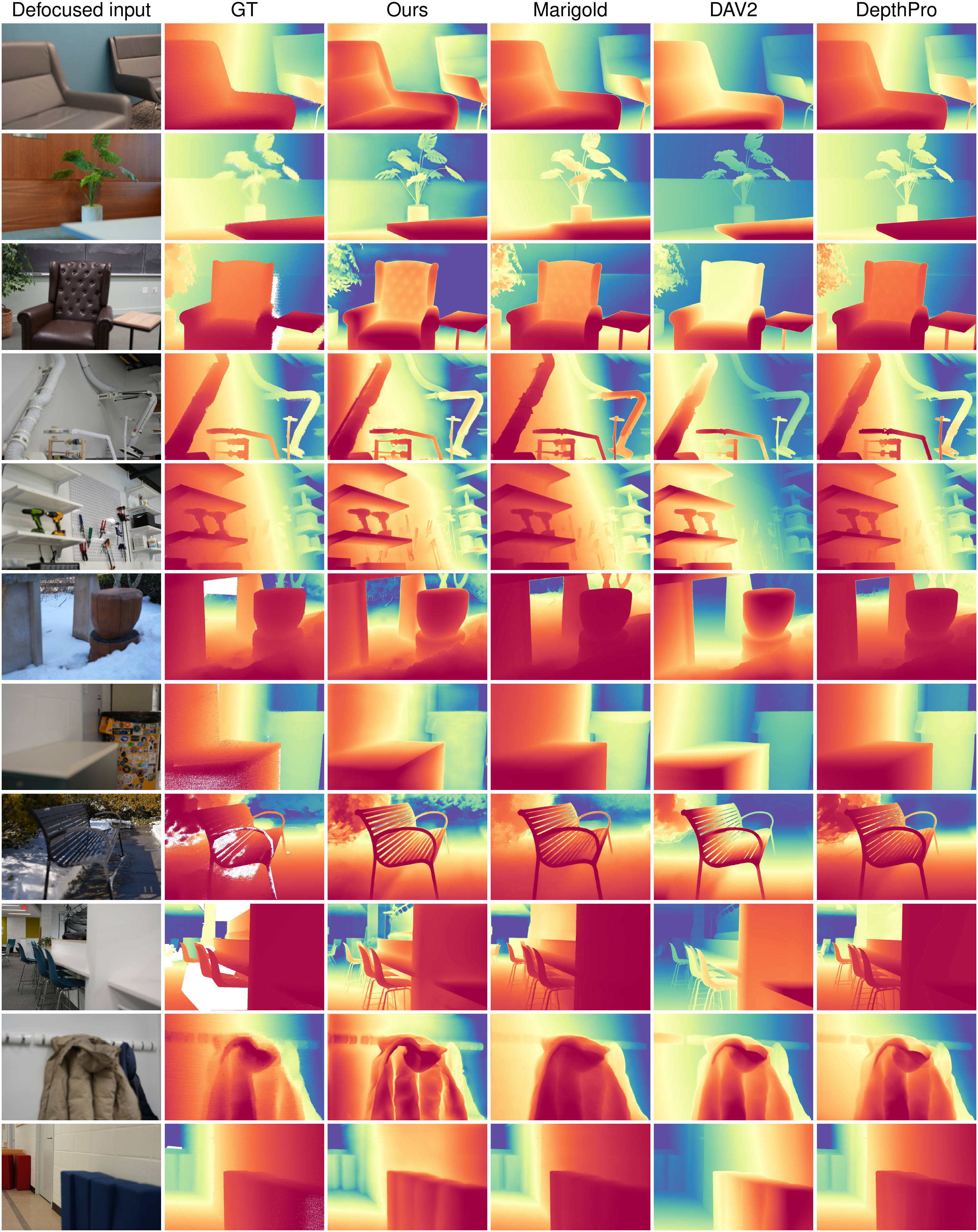}
    \caption{\textbf{Additional qualitative results.} Showcasing our method and SOTA method performance on the ZEDD dataset. Our method performs inference on a defocused image as input, whereas the other methods use an all-in-focus image as input.}
    \label{fig:qual_additional}
\end{figure*}

We present additional qualitative comparisons against SOTA methods on the ZEDD dataset in \Cref{fig:qual_additional}. Notably, while baseline methods take an all-in-focus image as input, our method operates directly on a single defocused image. 

Despite the lack of all-in-focus sharpness, our approach predicts metric depth maps that closely align with the ground truth (GT) across diverse indoor and outdoor scenes. Specifically, our method preserves fine geometric structures and sharp object boundaries—such as the thin slats of the outdoor park bench (row 8), the delicate foliage of the potted plant (row 2), and the slender legs of the barstools (row 9). Furthermore, our model demonstrates strong robustness to complex, thin structural elements like the overhead pipes and mechanical arms (row 4) and tools on the pegboard (row 5), avoiding the over-smoothing artifacts visible in competing methods. In scenes with large uniform surfaces or challenging lighting, such as the tufted leather armchair (row 3) and the hanging winter coat (row 10), our method maintains accurate relative depth ordering and local surface detail, outperforming Depth Anything V2 which exhibits noticeable scale/shift discrepancies (e.g., rows 1, 3, and 9). Finally, in regions where the sensor ground truth contains missing or noisy measurements (e.g., rows 6, 7, 8, and 9), our method produces clean, spatially coherent depth completions.

We include a self-contained, offline HTML viewer (\texttt{index.html} in the \texttt{supplemental\_website} folder) in the supplementary archive for interactive inspection of our qualitative results.

\clearpage

\end{document}